# A Comparative Study of Geminate Duration in Arabic: Mandarin Speakers' Production Patterns

Chih-Han Lin

Graduate Institute of Linguistics, National Taiwan University

r13142001@ntu.edu.tw

## Abstract

This study provides an investigation of Mandarin speakers' pronunciation patterns in Arabic, specifically in geminate duration. Geminate consonants play a crucial role in Arabic, as they convey significant differences in meaning. Research shows that geminate consonants in Arabic are typically twice the duration of singletons (Trigui et al., 2010), with this length serving as the primary feature distinguishing them. This durational contrast is essential in Arabic phonology but presents challenges for Mandarin speakers, who primarily rely on tonal rather than durational cues for meaning differentiation. Additionally, gemination often influences vowel length, typically shortening the preceding vowel or lengthening the following one (Ferrat & Guerti, 2017; Trigui et al., 2010). The results of this study reveal that Mandarin speakers do not replicate the same durational patterns as Arabic native speakers in either consonant or vowel production. Specifically, Mandarin speakers produce singletons with longer durations compared to those of native Arabic speakers. These findings highlight cross-linguistic challenges in speech production and have important implications for the phonetic instruction of Arabic for Mandarin-speaking learners.

## Introduction & Literature Review

Geminate consonants, or long consonants, are a key feature in many languages, including Arabic. They are traditionally analyzed as extended consonants, similar to long vowels with the feature [+long], in contrast to their counterparts, singletons or short consonants (Chomsky & Halle, 1968; Kenstowicz & Pyle, 1973). Their functions vary across languages, for example, in Arabic, they can occur lexically, as part of a verb or noun, or phonologically, as the result of total assimilation. Depending on their position in a word, geminates may appear word-initially, word-medially (intervocalically), or word-finally. However, cross-linguistically, geminates most commonly occur word-medially, while word-initial geminates are the least frequent (Blevins, 2005).

Although the number of geminate consonants is generally equal to or smaller than that of singletons, Arabic allows all singletons to become geminates. Moreover, in some Arabic dialects (e.g., Moroccan, Levantine, and Gulf Arabic), geminates are permitted in all word positions (Topintzi & Davis, 2017). In contrast, Mandarin imposes strict constraints on consonant clusters and does not allow geminates in any position. This significant structural difference may contribute to the challenges Mandarin learners face when acquiring Arabic pronunciation.

Another challenge for Mandarin learners is their sensitivity to duration. Arabic is a quantity-sensitive language, where the duration of long consonants or vowels is distinct from their short counterparts and carries meaning. Conversely, Mandarin is a tonal language, where duration does not serve as a meaning-distinguishing feature. This fundamental difference may further complicate the acquisition of Arabic phonology for Mandarin learners.

The phonetic realization of the contrast between geminate and singleton consonants, as well as their temporal influence on surrounding vowels, has been the focus of extensive research (Abdulrahman & Ramamoorthy, 2018; Ferrat & Guerti, 2017; Trigui et al., 2010). The general consensus is that duration plays a major role in distinguishing geminate consonants from singletons. Recent studies suggest that vowels preceding geminates tend to shorten, while those following geminates often lengthen in certain languages (Al-Tamimi et al., 2010; Aoyama, 2002; Khattab & Al-Tamimi, 2008). However, other research indicates that geminates may not significantly affect the duration of surrounding vowels, considering this influence negligible (Ghalib, 1984; Hassan, 2002). Due to these inconclusive findings regarding vowel duration, this study focuses specifically on the comparison of consonant duration.

Over the past few decades, research has consistently shown that L2 speech learning is hindered by linguistic biases rooted in L1 experience. Early models, such as the Contrastive Analysis Hypothesis (CAH, Lado, 1957) and the Critical Period Hypothesis (CPH, Lenneberg, 1967), attributed these difficulties to neural maturation and habit formation. CAH predicted L2 challenges by comparing the differences between L1 and L2 sound systems, while CPH emphasized the declining plasticity of the brain in adulthood. However, the notion that "earlier is better" has been challenged by more recent perception-based models, such as the Perceptual Assimilation Model (PAM, Best & Tyler, 2007) and the Speech Learning Model (SLM-r, Flege & Bohn, 2021).

PAM focuses on perceptual category differences, predicting that L2 learners face challenges when two L2 sounds are perceived as belonging to the same L1 category. On the other hand, SLM-r emphasizes phonetic dissimilarity, comparing an L2 sound to its closest counterpart in L1 rather than analyzing pairs of L2 sounds. Both models highlight how L1 perception biases hinder but not block L2 speech acquisition. Applying these concepts, Mandarin learners of Arabic are likely to face challenges with unfamiliar Arabic consonants that are absent from Mandarin, including the accurate production of geminate consonants.

Despite these theoretical insights, previous research has not extensively examined how Mandarin learners produce geminate consonants, particularly in terms of duration. This research gap serves as the basis for the current study, which aims to explore the cross-linguistic challenges faced by Mandarin learners of Arabic and provide insights for improving phonetic instruction. The following research questions guide this study:

- Do Mandarin learners' patterns of geminate consonant production differ from those of native Arabic speakers?
- If differences exist, how do they manifest in terms of duration?

- Are consonants absent in Mandarin more challenging for Mandarin learners to produce accurately compared to other consonants?

# Methods

## Transcription

This study utilized a set of recordings based on the transcription shown in Table 1. Ten consonants were recorded. The column labeled "SWM" (Same With Mandarin) indicates whether each singleton exists in Mandarin, allowing us to assess whether the absence of a sound in the learners' L1 affects their pronunciation difficulty. All words followed the pattern "fa+S/G+a+la," where only the middle singleton (S) or geminate (G) varied between counterparts. Among the ten words, three were real Arabic words, while the others were pseudo-words, as indicated in the "Gloss" column.

**Table 1.** *List of Selected Consonants and Word Patterns Used in the Study*

| Singleton | SWM | Geminate | Words<br>(Singleton / Geminate) | Gloss |
| --- | --- | --- | --- | --- |
| ʔ | NO | ʔʔ | فعَّل / فعل | To do / To scan |
| b | NO | bb | فبَّل / فبل | Pseudo |
| d | NO | dd | فدَّل / فدل | Pseudo |
| ð | NO | ðð | فذَّل / فذل | Pseudo |
| dˤ | NO | dˤdˤ | فضَّل / فضل | To be better / To prefer |
| ðˤ | NO | ðˤðˤ | فظَّل / فظل | Pseudo |
| m | YES | mm | فمَّل / فمل | Pseudo |
| k | YES | kk | فكَّل / فكل | Pseudo |
| h | YES | hh | فهَّل / فهل | Pseudo |
| t | YES | tt | فتَّل / فتل | To twist / To twist |

## Participants and Equipment

This study involved a total of 17 undergraduate Mandarin-speaking students from the Department of Arabic Language and Culture at National Chengchi University (NCCU) and 4 native Arabic speakers, all of whom were Jordanian. Among the student group, only 12 participants were included in the analysis. The remaining 5 were excluded due to either pronunciation errors[1] or recordings with insufficient volume for analysis. The selected students were evenly distributed across three academic years (freshman, sophomore, and junior), with 4 students per year. The gender distribution was 7 males and 5 females.

In the native speaker group, the gender ratio was 3 males to 1 female. Three participants used their own devices (iPhone or laptop) to record their samples and sent the WAV files for analysis, while the remaining one participant recorded his samples under the same conditions as the students. All students' recordings were made using an Alctron UM100 USB studio microphone with a sampling rate of 48 kHz. These recordings were conducted in a quiet classroom setting.

## Segmentation and Analysis

Six of the ten recorded singleton–geminate pairs were analyzed in the present study: /b/ and /bb/, /m/ and /mm/, /k/ and /kk/, /ð/ and /ðð/, /ðˤ/ and /ðˤðˤ/, and /dˤ/ and /dˤdˤ/. The remaining four pairs (/ʔ/, /d/, /h/, /t/ and their geminate counterparts) are left for future analysis.

Each word was segmented into five parts (e.g., *fabala* was segmented into /f/, /a/, /b/, /a/, and /la/). However, since some students tended to omit or shorten the final vowel "a," resulting in a pronunciation more akin to *fabal*, the segmentation reflected this variation. The duration of each segment, as well as the total word duration, was extracted with a Praat script (Boersma & Weenink, 2024). Descriptive statistics and figures were produced in R and Python, and the t-tests and the one-way ANOVA were run with the SciPy library in Python.

[1] For example, some participants pronounced the consonant /dˤ/ as /sˤ/, and the /b/ as /n/.

# Results

## Geminate and Singleton Duration

The box plot results for the two groups are presented in Figure 1 (native speakers) and Figure 2 (L2 learners). The x-axis represents the six pairs of consonants, while the y-axis displays their durations in milliseconds.

As shown in Figure 1, the native speaker group exhibits clear distinctions in median durations for each consonant pair, with non-overlapping interquartile ranges between singleton and geminate consonants. Although the interquartile ranges for geminate consonants within each pair are larger, this may be due to the small sample size.

In contrast, Figure 2 reveals that the median durations for each pair in the L2 learner group are closer to one another, with several pairs showing almost overlapping interquartile ranges, particularly for consonants absent in Mandarin. For example, overlap is observed in the durations of /ð/ and /ðð/, /ðˤ/ and /ðˤðˤ/, and /dˤ/ and /dˤdˤ/. However, an exception is evident in the pair /b/ and /bb/, which, despite being absent in Mandarin, displays the most pronounced contrast in duration among all pairs in the L2 learner group.

**Figure 1.** *Box Plot of Consonant Durations for Native Speakers*

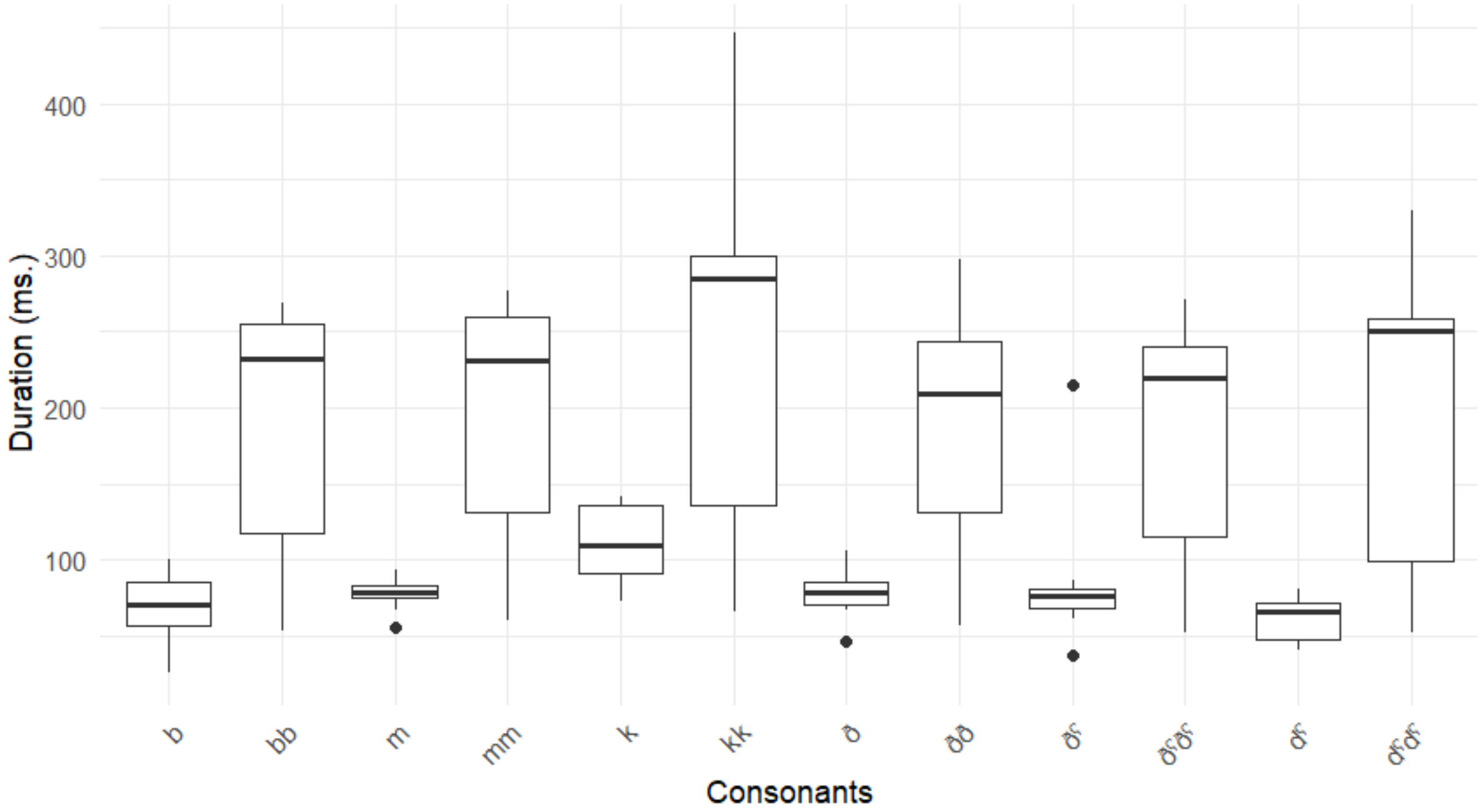

**Figure 2.** *Box Plot of Consonant Durations for L2 Learners*

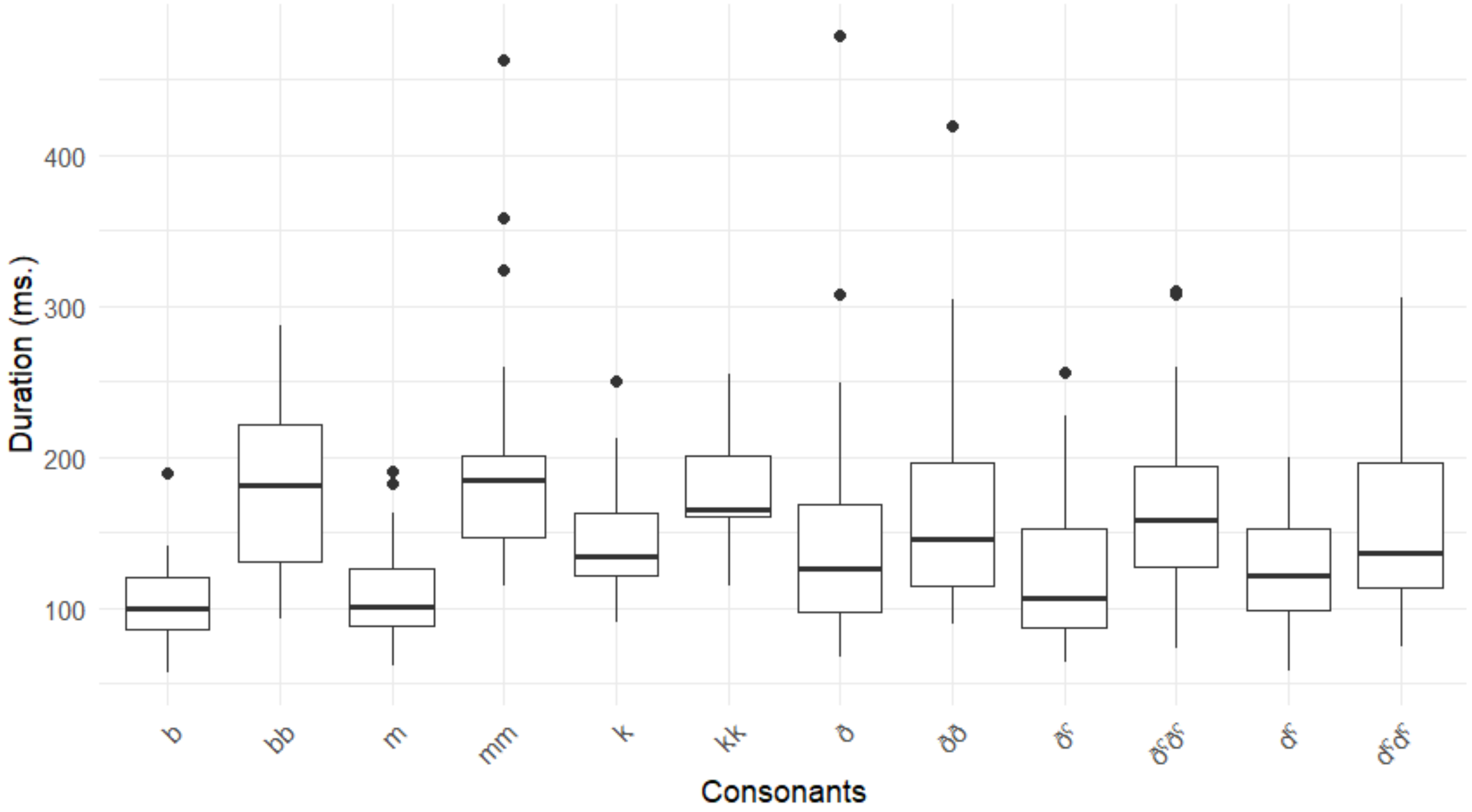

The mean consonant durations are presented in Table 2 for native speakers and Table 3 for L2 learners. The "Pairs" column indicates the consonant pair for each row, while the "Singleton Mean" and "Geminate Mean" columns provide the average durations for singleton and geminate consonants, respectively. The final column, "Ratio G_to_S," represents the ratio of the geminate mean duration to the singleton mean duration.

As shown in the tables, the ratios for each pair in the native speaker group are consistently above 2, with some reaching as high as 3. In contrast, the ratios for each pair in the L2 learner group are all below 2, which serves as a key distinguishing feature between the two groups.

**Table 2.** *A Comparison of Singleton vs. Geminate Consonants for Native Speakers*

| Pairs | Singleton Mean | Geminate Mean | Ratio G_to_S |
| --- | --- | --- | --- |
| b vs bb | 69.357 | 189.473 | 2.732 |
| m vs mm | 77.403 | 193.787 | 2.504 |
| k vs kk | 110.980 | 242.147 | 2.182 |
| ð vs ðð | 78.482 | 189.052 | 2.409 |
| ðˤ vs ðˤðˤ | 84.340 | 184.015 | 2.182 |
| dˤ vs dˤdˤ | 60.016 | 191.874 | 3.197 |

**Table 3.** *A Comparison of Singleton vs. Geminate Consonants for L2 Learners*

| Pairs | Singleton Mean | Geminate Mean | Ratio G_to_S |
|---|---|---|---|
| b vs bb | 103.314 | 179.682 | 1.739 |
| m vs mm | 110.731 | 198.850 | 1.796 |
| k vs kk | 145.109 | 178.707 | 1.232 |
| ð vs ðð | 151.752 | 167.869 | 1.106 |
| ðˤ vs ðˤðˤ | 127.119 | 170.927 | 1.345 |
| dˤ vs dˤdˤ | 125.755 | 157.231 | 1.250 |

To explore the ratio differences, segment proportions for each word are shown in Figure 3 (native speakers) and Figure 4 (L2 learners).

**Figure 3.** *Phoneme Duration Proportions in Words for Native Speakers*

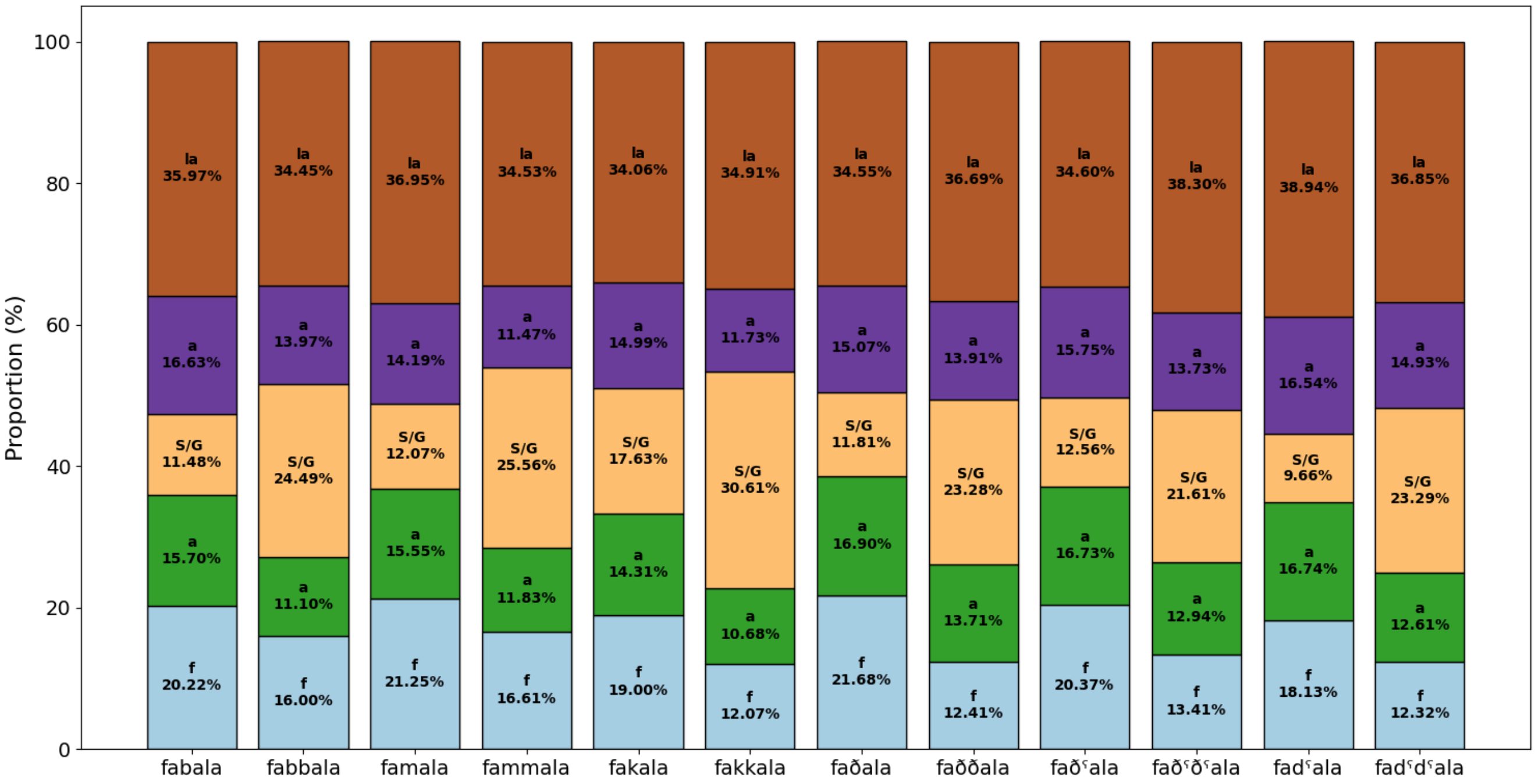

*Note.* The segment "S/G" stands for singleton or geminate

**Figure 4.** *Phoneme Duration Proportions in Words for L2 Learners*

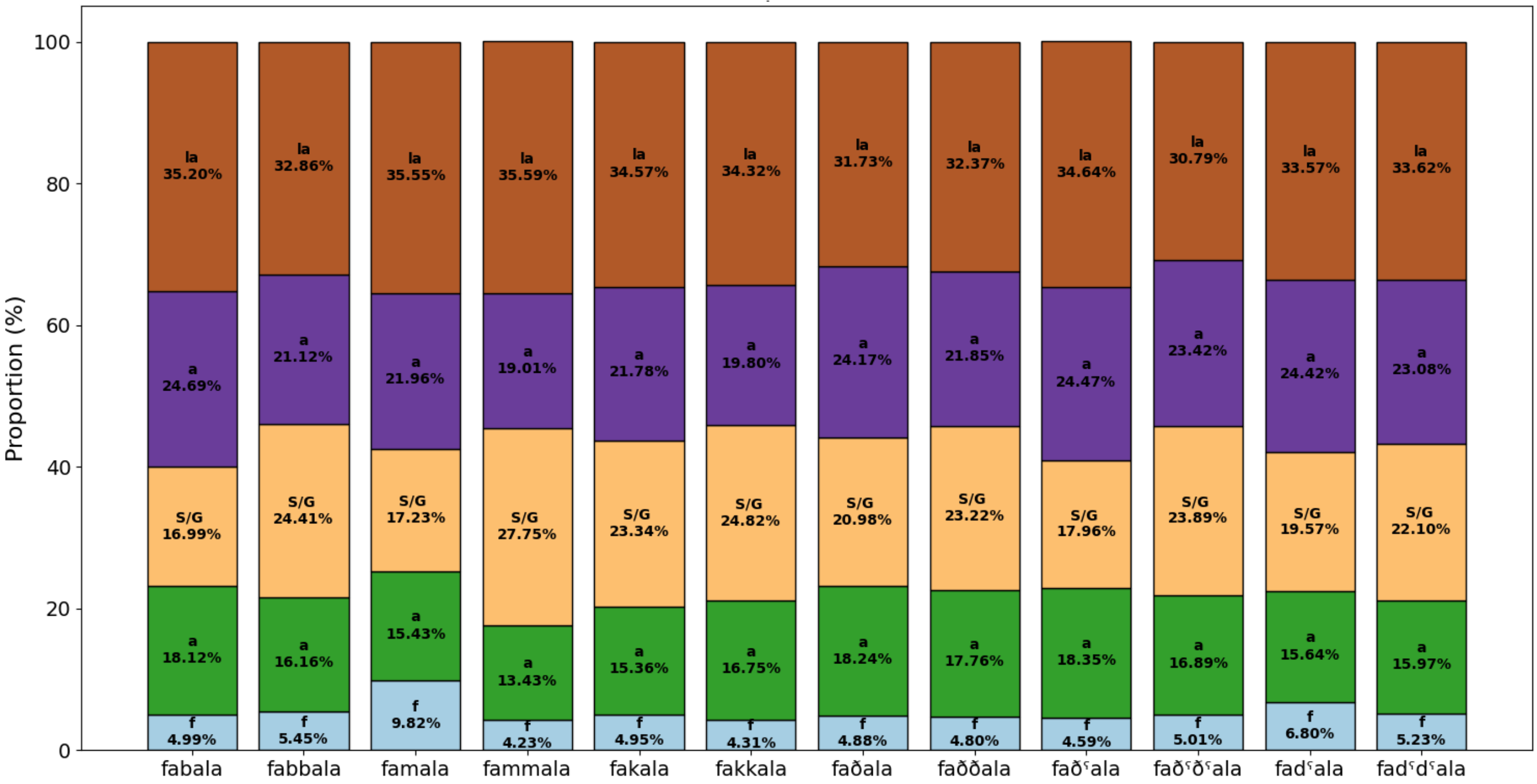

*Note.* The segment "S/G" stands for singleton or geminate

An interesting finding is that the proportion of geminates (**S/G** in the figures) shows minimal difference between the groups. However, singleton durations (also represented by **S/G**) are notably shorter in the native speaker group, potentially explaining their higher geminate-to-singleton ratio compared to L2 learners.

Finally, an independent-samples t-test was conducted for each consonant (S/G) to compare its proportion of word duration between the two groups, and the p-values were adjusted for the 12 comparisons with the Holm (1979) method. As Table 4 shows, no geminate proportion differs significantly between the groups. The singleton proportions of /b/, /m/, /ð/ and /dˤ/ differ significantly after correction (adjusted $p < .05$), while those of /k/ and /ðˤ/ fall just short (adjusted $p = .0505$).

**Table 4.** Independent Samples t-Test Results for S/G Proportions Between Native Speakers and L2 Learners

| Consonant | t | p | Holm-adjusted p | Significant |
| --- | --- | --- | --- | --- |
| b | 3.916 | .0004 | .0047 | Yes |
| bb | 0.154 | .8784 | 1.0000 | No |
| m | 3.723 | .0008 | .0076 | Yes |
| mm | 0.765 | .4497 | 1.0000 | No |
| k | 2.917 | .0063 | .0505 | No |
| kk | -1.396 | .1725 | 1.0000 | No |
| ð | 3.032 | .0047 | .0423 | Yes |
| ðð | 0.275 | .7852 | 1.0000 | No |
| ðˤ | 2.892 | .0067 | .0505 | No |
| ðˤðˤ | 0.997 | .3258 | 1.0000 | No |
| dˤ | 5.549 | $< .0001$ | $< .0001$ | Yes |
| dˤdˤ | -0.068 | .9465 | 1.0000 | No |

*Note.* Adjusted p-values use the Holm (1979) method across all 12 tests. Significant = adjusted $p < .05$.

## Other findings Between Two Groups

In addition to geminate and singleton durations, this study revealed other notable differences. As shown in **Figures 3 and 4**, the proportion of the /f/ phoneme is significantly larger in the native speaker group (mean: 16.95%) compared to the L2 learner group (mean: 5.41%). Regarding vowel proportions, both vowels preceding geminates (green) and following geminates (purple) are shortened in the native speaker group. In contrast, this shortening is only observed for vowels following geminates in the L2 learner group.

To investigate whether the year of study influenced the production of singletons and geminates, a one-way ANOVA was conducted among L2 learners spanning three academic years (freshman to junior, with four participants per year). The results showed no significant differences in singleton or geminate proportions across the three years ($p > .05$).

## Discussion

The results above provide insight into why Arabic is considered a quantity-sensitive language, as evidenced by the consonant durations shown in Figure 1. In the native speaker group, the interquartile ranges for singleton and geminate consonants do not overlap, and the ratio of geminate to singleton durations (as shown in Tables 2 and 3) is consistently higher than that of the L2 learner group. This indicates that native speakers of Arabic rely on a more distinct temporal difference to differentiate between long and short consonants.

In contrast, the L2 learners exhibit overlap in the durations for three consonant pairs, and their ratios of geminate to singleton durations are smaller than those of native speakers. This pattern suggests that Mandarin-speaking learners struggle to produce the appropriate temporal length needed to clearly distinguish between long and short consonants.

Specifically, the native speaker group shows geminate-to-singleton ratios consistently between 2 and 3, whereas the L2 learner group shows ratios between 1 and 2. This discrepancy may stem from differences in singleton durations. While the proportion of geminates within each word does not differ significantly between the two groups, singletons take up a smaller proportion of the word in the native speaker group, significantly so for four of the six pairs after correction for multiple comparisons. This finding highlights that the key difference between the two groups lies in the production of singletons.

Other findings include variations in vowel durations and the /f/ phoneme. The difference in /f/ durations could be due to participants feeling shy or uncomfortable while pronouncing this phoneme, resulting in less accurate aspiration recordings. In contrast, native speakers recorded with more confidence and at a louder volume, which may explain the disparity in /f/ phoneme production.

Regarding the surrounding vowels, the native speaker group exhibits a proportional shortening of the preceding vowels, consistent with the findings of Al-Tamimi et al. (2010), Trigui et al. (2010) and Ferrat and Guerti (2017). However, the following vowels are also shortened, which differs from the results in Ferrat and Guerti (2017), but aligns with the observations in Abdulrahman and Ramamoorthy (2018). In contrast, this pattern of shortened preceding vowels is not observed in the L2 learner group. This inconsistency may result from Mandarin-speaking students struggling to produce the appropriate vowel lengths.

Finally, the question of whether the absence of certain consonants in Mandarin affects L2 learners' speech production remains inconclusive. From the perspective of median and interquartile ranges, only the three absent consonants show overlapping durations, with the exception of the /b/ phoneme, which exhibits the most distinct contrast between singleton and geminate. Regarding the mean durations in Tables 2 and 3, the pair /k/ vs /kk/ exists in Mandarin, yet its ratio (1.232) is lower than those of three of the four absent pairs: /b/ vs /bb/ (1.739), /dˤ/ vs /dˤdˤ/ (1.250) and /ðˤ/ vs /ðˤðˤ/ (1.345). Only /ð/ vs /ðð/ (1.106) is lower. These results challenge the hypothesis that the absence of consonants in Mandarin influences L2 learners' production of these sounds. However, further analysis of other consonants not included in this study is needed to draw more definitive conclusions.

# Conclusion

This study examined the production of geminate and singleton consonants by Mandarin-speaking learners of Arabic, focusing on duration differences. The results revealed that Mandarin-speaking learners differ from native speakers, particularly in their production of singleton consonants, which tend to be longer than those of native speakers. This extended duration results in smaller geminate-to-singleton ratios, reducing the distinction between long and short consonants in their speech.

Regarding the influence of consonants absent in Mandarin, the findings were inconsistent across different consonants, suggesting that additional research is needed to draw definitive conclusions. Future studies should consider other acoustic features, such as formants and intensity, to provide a more comprehensive understanding of L2 learners' speech production. Additionally, non-acoustic factors, such as gender, should be included in the analysis to further explore their potential impact on L2 phonetic acquisition.

This study has several limitations. The native speaker group was small ($n = 4$), and three of its members recorded themselves on their own devices rather than in the classroom setting used for the learners. Each participant contributed several tokens, and the t-tests treated these tokens as independent observations; a mixed-effects model with participant as a random effect would account for this dependence. Finally, only six of the ten recorded pairs were analyzed.

*Data availability.* The recordings are not publicly available in order to protect participant privacy. The duration measurements and analysis scripts are available from the author upon request.